\RequirePackage{fix-cm}
\documentclass[conference]{IEEEtran}
\usepackage{times}
\usepackage[numbers,sort&compress]{natbib}
\newcommand{\natexlab}[1]{}
\usepackage{amsmath,amssymb,graphicx,booktabs,stfloats}
\usepackage{tikz}
\definecolor{ResultInk}{HTML}{1F2E34}
\definecolor{ResultMuted}{HTML}{465961}
\definecolor{ResultBlue}{HTML}{215B68}
\definecolor{ResultShared}{HTML}{BDCDD0}
\definecolor{ResultLoss}{HTML}{A45439}
\definecolor{ResultNeither}{HTML}{E8E6E0}
\definecolor{ResultLine}{HTML}{CCD4D4}
\newcommand{\PairFace}[2]{\fontsize{#1}{#2}\selectfont}
\newcommand{\ResultTableSetup}{\rmfamily\fontsize{8.6}{10.3}\selectfont
  \renewcommand{\arraystretch}{1.15}\setlength{\tabcolsep}{2pt}
  \setlength{\aboverulesep}{2.1pt}\setlength{\belowrulesep}{2.2pt}}
\newcommand{\stTabName}[1]{{\fontsize{9.0}{10.6}\selectfont\bfseries #1}}
\newcommand{\stMethod}[1]{{\color{ResultBlue}\bfseries #1}}
\newcommand{\stTabHead}[1]{{\color{ResultMuted}\fontsize{7.9}{9}\selectfont #1}}
\newcommand{\stNote}[1]{{\fontsize{7.9}{9.5}\selectfont\color{ResultMuted}#1\par}}

\usepackage[bookmarks=true,hidelinks]{hyperref}

\AtBeginDocument{%
  \setlength{\abovedisplayskip}{5.5pt plus 2.5pt minus 1.5pt}%
  \setlength{\belowdisplayskip}{5.5pt plus 2.5pt minus 1.5pt}%
}

\newcommand{\PaperTitleLead}{From Editable Task Rules to Robot Videos}
\newcommand{\PaperTitleSubject}{A Spatiotemporal Code World Model}
\newcommand{\PaperTitle}{\PaperTitleLead: \PaperTitleSubject}
\hypersetup{
  pdftitle={\PaperTitle},
  pdfauthor={Zezhi Liu, Hongjin Chen, Jingwen Sun, Shaojie Ren, Peiyan Tu, Chen Gao, Xin Jin, Zhibo Chen},
  pdfsubject={ST-CWM for specification-conditioned robot video generation}
}

\newcommand{\NavTasksN}{24}
\newcommand{\NavDirectPass}{13}
\newcommand{\NavSpecPass}{23}
\newcommand{\NavEarlyN}{12}
\newcommand{\NavDirectEarly}{12}

\newcommand{\NavLateN}{12}
\newcommand{\NavDirectLate}{1}
\newcommand{\NavSpecLate}{11}
\newcommand{\NavHistN}{120}
\newcommand{\NavDirectHist}{76}
\newcommand{\NavSpecHist}{115}

\newcommand{\HomeN}{24}
\newcommand{\HomeStops}{48}
\newcommand{\HomeBoth}{11}
\newcommand{\HomeHit}{35}

\newcommand{\LampN}{24}
\newcommand{\LampPlain}{10}
\newcommand{\LampSurface}{19}
\newcommand{\LampPost}{21}

\newcommand{\HeatN}{24}
\newcommand{\HeatPlain}{23}
\newcommand{\HeatDetailed}{19}
\newcommand{\HeatSurface}{24}
\newcommand{\HeatPost}{24}

\newcommand{\PotPosesN}{24}

\newcommand{\PotRenderableN}{44}
\newcommand{\PotCalibratedN}{40}
\newcommand{\PotFilmsN}{88}
\newcommand{\PotFitSingle}{21}
\newcommand{\PotFitDouble}{23}
\newcommand{\PotIndSingle}{19}
\newcommand{\PotIndDouble}{5}
\newcommand{\PotOrdGlow}{27}
\newcommand{\PotActGlow}{27}
\newcommand{\PotOrdTerm}{26}

\newif\ifanonymous
\anonymousfalse

\ifanonymous
  \author{Author Names Omitted for Anonymous Review}
\else
  \author{%
    \IEEEauthorblockN{%
      {\normalfont\small Code:\enspace
        \textcolor{ResultBlue}{\url{https://github.com/AricLau07/ST-CWM-A-Spatiotemporal-Code-World-Mode}}}\\[4pt]
      Zezhi Liu$^{1,2}$,\quad
      Hongjin Chen$^{3,2}$,\quad
      Jingwen Sun$^{4,2}$,\quad
      Shaojie Ren$^{5,2}$,\\[1.5pt]
      Peiyan Tu$^{6,2}$,\quad
      Chen Gao$^{7,2}$,\quad
      Xin Jin$^{8,2}$,\quad
      Zhibo Chen$^{4,2}$%
    }
    \vspace{2.5pt}
    \IEEEauthorblockA{%
      \fontsize{9.4}{10.8}\selectfont
      $^{1}$Nankai University\quad
      $^{2}$Beijing Zhongguancun Academy\quad
      $^{3}$Harbin Institute of Technology\\
      $^{4}$University of Science and Technology of China\quad
      $^{5}$University of the Chinese Academy of Sciences\\
      $^{6}$Zhejiang University\quad
      $^{7}$Tsinghua University\quad
      $^{8}$Eastern Institute of Technology, Ningbo\\[-9pt]%
    }%
  }
  \IEEEaftertitletext{\vspace{-1.55\baselineskip}}
\fi

\begin{document}
\title{\PaperTitleLead:\\\PaperTitleSubject\ifanonymous\else\vspace{-8pt}\fi}
\maketitle

\begin{abstract}
Robots must satisfy coupled spatial and temporal requirements as they navigate indoor spaces and manipulate objects. Code world models render simulated robot actions into realistic videos for policy learning and evaluation, yet a physically valid trajectory can still produce a misleading demonstration if rendering alters the event that called for an action. We introduce the Spatiotemporal Code World Model (ST-CWM), which uses one bounded task specification to select robot controls, condition video generation, and audit the finished video. ST-CWM binds predicates to scene entities, checks temporal clauses during control search, records event clocks during execution, and clamps unoccluded space-time latent cells inside a frozen video generator. On two navigation layouts, parsing instructions into bounded specifications and solving satisfied all five signal histories on \NavSpecPass/\NavTasksN{} tasks versus \NavDirectPass/\NavTasksN{} for direct selection (\NavSpecLate/\NavLateN{} versus \NavDirectLate/\NavLateN{} on late windows). Across \PotPosesN{} kitchen pot poses sharing identical endpoints, fitted planning solved \PotFitSingle/\PotPosesN{} single-visit and \PotFitDouble/\PotPosesN{} double-visit tasks (\PotRenderableN{} total) while held-out replay exposed re-grasp drift (\PotIndDouble/\PotPosesN{}), and rendering all \PotRenderableN{} solved plans into \PotFilmsN{} paired 664-frame videos showed zero net gain from activity-timed text over heat-state text on persistent stove glow (\PotActGlow/\PotRenderableN{} each). Clamping visible surface latents raised joint signal-and-response fidelity from \LampPlain/\LampN{} to \LampSurface/\LampN{} and on-time coil cooling over matched event text from \HeatDetailed/\HeatN{} to \HeatSurface/\HeatN{}, tracking a one-second delay within 22--26 frames across twelve paired seeds (MAE 1.33 frames).
\end{abstract}
\IEEEpeerreviewmaketitle

\begin{figure*}[!b]
\centering\includegraphics[width=.89\textwidth]{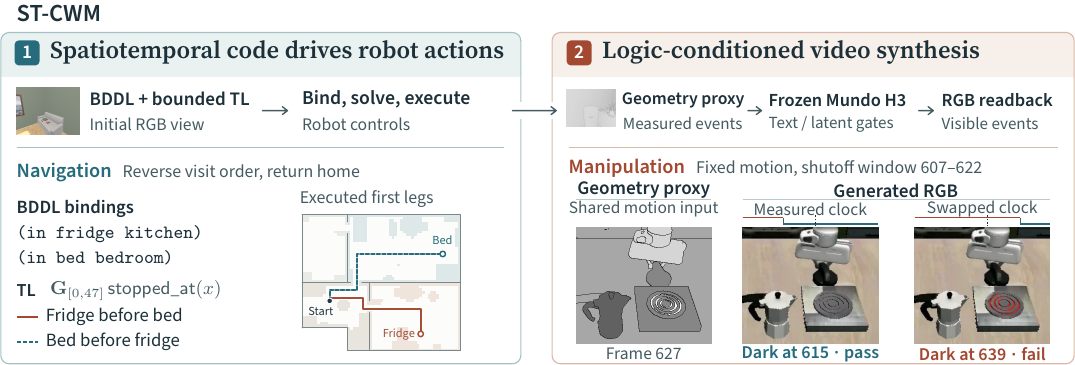}
\caption{Reversing the required order of the fridge and bed stops changes the robot's route from the same living-room view (left, ProcTHOR house 399). The two kitchen videos (right) share a geometry proxy whose frames tell the renderer where the gripper, pot and burner are as the robot moves. At frame 627 the coil is dark under the measured burner clock and still glows when only that clock is swapped.}
\label{fig:overview}
\end{figure*}

\section{Introduction}
\begin{figure*}[!t]
\centering\includegraphics[width=.90\textwidth]{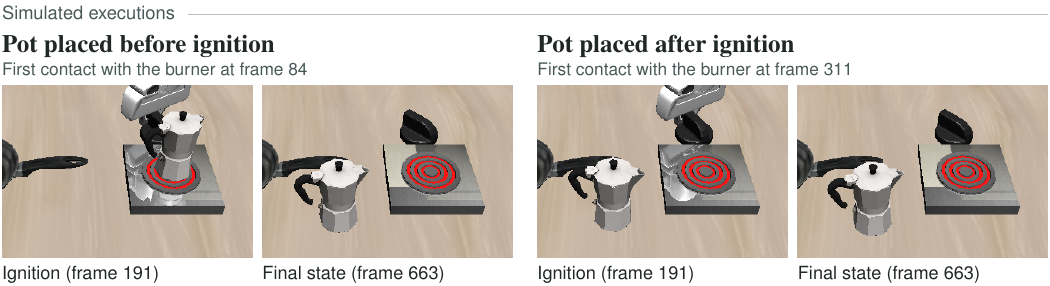}
\caption{Changing one word changes the required action order under a shared endpoint. Both simulated executions ignite the burner at frame 191. The pot first contacts the burner at frame 84 under the \emph{before} rule and at frame 311 under the \emph{after} rule. At frame 663 both end with the pot on the table and the burner lit.}
\label{fig:potorder}
\end{figure*}

Ask a kitchen robot to place a moka pot on a burner \emph{before} switching on the heat, then return it to the table. Now change \emph{before} to \emph{after}. Under either rule, the episode begins from the same view and ends with the pot on the table beside a lit burner. Comparing initial and final frames cannot reveal which instruction the robot obeyed; that distinction lives around ignition. Worse, even when simulated motion is held fixed, changing when the burner visibly glows or cools alters the rule a viewer sees (Fig.~\ref{fig:overview}, right). If rendering makes the coil glow too early, a trajectory that physically obeyed \emph{after} depicts \emph{before} (Fig.~\ref{fig:potorder}).

Code world models synthesize diverse demonstrations from one observed scene without collecting new physical rollouts for every variation. In Mundo's visual real-to-sim-to-real pipeline, an executable scene program simulates prescribed actions and exports a geometry proxy to guide a video diffusion renderer back into the observed appearance \citep{mundo}. Navigation Code World Model (NavCWM) decouples semantic path planning in an executable 3D environment from view synthesis \citep{navcwm}. Videos generated through such pipelines guide manipulation, supply observations for policy learning, and benchmark policies \citep{gen2act,roborender,worldeval,worldgym}. Reaching the goal pose, however, is only part of a valid demonstration. When tasks depend on reactive cues, visit order, dwell duration, or timed state changes, rendering drift can sever cue-action causality: an invented second blue flash mid-episode depicts a second command that the robot never answers.

Our Spatiotemporal Code World Model (ST-CWM) governs execution and rendering with one formal specification (Fig.~\ref{fig:overview}). Upstream, ST-CWM binds Behavior Domain Definition Language (BDDL) names \citep{behavior,libero} to calibrated scene entities and searches controls against bounded temporal clauses (Fig.~\ref{fig:overview}, left). Downstream, it records event intervals on the execution clock, projects unoccluded task surfaces into the camera, and clamps space-time latents inside frozen Mundo H3 \citep{mundo}. Across simulator traces, geometry proxies, and generated RGB, three-valued runtime verification \citep{runtimeverification} separates confirmed passes from visible contradictions and undecidable clauses.

Five preregistered 24-unit studies and an 88-video manipulation cohort support three contributions:
\begin{enumerate}
\setlength{\itemsep}{1.2pt}
\item \emph{Specification-grounded control and transfer auditing.} Prefix-monitored search maps edits in visit order, reactive arrival windows, or stove-visit counts to distinct controls under shared endpoints. Held-out physical replay isolates combined parsing-and-search gains on timed navigation (\NavSpecPass/\NavTasksN{} versus \NavDirectPass/\NavTasksN{}), while comparing fitted plans against held-out replays exposes open-loop re-grasp drift in manipulation (\PotIndSingle/\PotPosesN{} single- versus \PotIndDouble/\PotPosesN{} double-visit replay across \PotPosesN{} poses).
\item \emph{Measured event-clock clamping in a frozen renderer.} Whereas activity-timed text gives zero net gain over heat-state text on persistent stove glow across \PotFilmsN{} 664-frame kitchen videos (\PotActGlow/\PotRenderableN{} each), clamping visible surface latents raises joint signal-and-route fidelity from \LampPlain/\LampN{} to \LampSurface/\LampN{} and on-time coil cooling from \HeatDetailed/\HeatN{} to \HeatSurface/\HeatN{}.
\item \emph{Three-tier verification and counterfactual clock isolation.} Retaining ambiguous views as \emph{unknown} in fixed denominators, benchmarking post-render pixel overlays, and swapping 30 latent clock cells under fixed motion isolate action, unseen-room texture, and timing errors.
\end{enumerate}

\section{Related Work}
\emph{Temporal logic in robot planning and learning.} Formal methods provide unambiguous semantics for deadlines, ordering, and reactive obligations. Temporal-logic planners synthesize controls for timed vehicle visits and reactive navigation \citep{timednavigation,reactiveplanning}, while PDDLStream couples symbolic operator skeletons with continuous geometric feasibility \citep{pddlstream} over declarative predicates \citep{behavior,libero}. Learning-based planners and policies also condition decisions on logical structure: TeLoGraF guides flow-matching trajectory generation via temporal-logic graphs \citep{telograf}, and TL-VLA fuses visual tokens with task graphs to disambiguate temporal manipulation and navigation instructions \citep{tlvla}. ST-CWM extends executable temporal semantics into conditioning and auditing synthesized robot video.

\emph{Controllable world models and logic-guided video synthesis.} Video world models compose visual plans from language primitives \citep{robodreamer}, transfer manipulation demonstrations \citep{gen2act,roborender}, and render physically optimized trajectories \citep{optiworld}. Code world models make intermediate physical structure explicit in manipulation and navigation \citep{mundo,navcwm}, yet rigid geometry proxies omit zero-displacement state changes such as indicator lights or heating coils. Conversely, Temporal Specification Guidance (TSG) and LogicDirector steer text-to-video sampling via attention gradients or candidate selection \citep{tsg,logicdirector} without a physical execution clock. ST-CWM bridges both by measuring exact event intervals in simulation and clamping projected space-time latents inside a frozen proxy-conditioned renderer.

\emph{Auditing and verifying generated videos.} Three-valued runtime verification distinguishes inconclusive traces from passes and violations \citep{runtimeverification}. NeuS-V verifies temporal properties on text-to-video clips \citep{neusv}, PROWBench checks alignment with program states \citep{prow}, and SimPWM probes rendered grasps under fixed object motion \citep{simpwm}. Concurrent preprints examine simulation-render alignment: PhysVideo measures physical attributes from rendered pixels to reconcile drift \citep{physvideo}, and PrevisWorld benchmarks 3D previsualization across proxy tiers \citep{previsworld}. Complementing world-model policy evaluators \citep{worldeval,worldgym}, ST-CWM pairs rule edits on physical execution with counterfactual clock swaps under identical motion.

\section{Spatiotemporal Code World Model}
\subsection{Problem Formulation and Specification Contract}
ST-CWM receives an initial calibrated RGB image $I_0$, camera parameters $K$, a BDDL-style scene declaration $D$, and a bounded temporal rule $\varphi$ (optionally translated from natural language). It outputs executable controls $\pi$, a state trajectory $x_{0:T}$, a camera-aligned geometry proxy $p_{0:T}$, and a rendered RGB video $v_{0:T}$. All frame indices $t\in\{0,\dots,T\}$ and windows $[L,U]$ use the 0-based 24\,Hz command and video clock ($T=123$ in the arena; $T=663$, or $27.63\,\mathrm{s}$, in the kitchen), while arena physics integrates and checks predicates at 240\,Hz (ten substeps/frame).

Declaration $D$ binds symbolic names to simulator entities, spatial regions, and grounded predicates \citep{behavior,libero}: in the kitchen, $\mathsf{onBurner}(x_t)$ requires the pot's planar center to lie inside the burner region with force-bearing burner support and no finger contact; in navigation, $\mathsf{at}(s,x_t)$ denotes station occupancy and $\mathsf{stopped\_at}(s,x_t)$ adds translational and angular speed bounds. To avoid circular evaluation when planning from $I_0$, scene setup fits an estimated state $\hat{x}_0$ against $I_0$ for upstream search while reserving the held-out native source state $x_0^{\star}$ for independent physical replay.

Rules $\varphi$ combine Boolean connectives, ordering constraints, safety invariants, continuous holds, and anchored time windows. For $t+d-1\le T$, a continuous hold of $d$ frames starting at $t$ (written $\mathbf{G}_{[0,d-1]}P$ in Fig.~\ref{fig:overview}) is
\begin{equation}
\mathsf{hold}_d(P,t)=\bigwedge_{k=0}^{d-1}P(x_{t+k}).
\label{eq:hold}
\end{equation}
Each interval $[L,U]$ specifies an explicit clock origin: episode deadlines anchor to frame $0$, whereas reactive obligations start at a sensed cue. In the signal arena, let $a(c)$ and $b(c)$ denote the first and second stations prescribed for cue color $c$, and let $\tau_s(t)=\min\{k\in[t,T]\mid \mathsf{at}(s,x_k)\}$ ($\min\emptyset=\infty$) be the first entry frame into $s$ after a rising edge at $t$:
\begin{equation}
\begin{aligned}
  12 &\leq \tau_{a(c)}(t)-t \leq 32,\\
  L &\leq \tau_{b(c)}(t)-t \leq U.
\end{aligned}
\label{eq:clock}
\end{equation}
Although $[12,32]$ stays fixed when $[L,U]$ shifts later, avoiding early entry into $b(c)$ requires waiting longer at $a(c)$ while still reaching the hall in episode frames 118--123.

\subsection{Upstream Control Synthesis and Proxy Granularity}
\emph{Reactive and household navigation.} In the signal arena, a reactive policy branches on observing a blue or amber cue (or stays in the hall without a cue), and the solver filters motion candidates against arrival, dwell, wall-clearance, and return clauses across all cue histories. From natural language, a frozen LLM emits station bindings and window bounds for the solver rather than picking raw actions directly. In furnished ProcTHOR homes \citep{procthor}, grid search enforces room gates via Eq.~\eqref{eq:hold}: ``fridge before bed'' forbids bedroom entry until $\mathsf{hold}_{48}(\mathsf{stopped\_at}(\mathsf{fridge}),t)$ completes, followed by a 48-frame stop facing the bed and return to the start pose.

\emph{Prefix-monitored manipulation search.} Within LIBERO's kitchen \citep{libero}, PDDL-style operators parameterize grasp, stove placement, table return, open-gripper retreat, and ignition skills to depth five \citep{pddlstream}, while a lag-aware scheduler starts reverse knob turns 42 frames before requested thermal cutoffs. On four same-goal rules (zero stove visits, one before or after ignition, or two separated by a table return), shortest-path goal planning satisfied 1/4 rules in simulation, exhaustive depth-five search solved all 4/4 across 28 full rollouts, and ST-CWM's prefix monitor solved all 4/4 after evaluating just seven prefixes. Selected controls are frozen on $\hat{x}_0$ and replayed open-loop from $x_0^{\star}$.

\emph{Design audit of dense proxies versus sparse keyframes.} To test whether keyframe subsampling suffices before rendering, we audited 24-waypoint compression across 96 timed routes in 24 held-out two-door floorplans: 240\,Hz replay from uniform samples satisfied 39/96 rules, TL-event anchors reached 58/96 (and cut first-door H3 timing error from 140\,ms to 22\,ms across four paired pilot clips), geometric simplification preserved 92/96, and clearance-aware simplification retained all 96/96. Since simulation already provides complete 24\,Hz geometry, ST-CWM feeds dense 124-frame proxies (34-frame overlap, 90 new frames/chunk, 32 steps) to frozen Mundo H3 \citep{mundo}.

\subsection{Event-Conditioned Synthesis and Three-Tier Verification}
Geometry proxies encode depth and instance boundaries in homes and rigid shapes in the arena and kitchen, leaving zero-displacement surface states—lamp color or coil glow—unspecified. Beyond baseline \emph{heat-state text} (or static arena text) describing the scene schedule, we evaluate two event-conditioning interfaces for frozen H3: (1) \emph{activity/event-timed text} supplying measured chunk-local dwells, support, or contact intervals in language, and (2) \emph{ST-CWM surface clamping} in H3's spatiotemporal video-VAE latent grid of shape $T_{\mathrm{lat}}\times H_{\mathrm{lat}}\times W_{\mathrm{lat}}$.

A binary mask $M\in\{0,1\}^{T_{\mathrm{lat}}\times H_{\mathrm{lat}}\times W_{\mathrm{lat}}}$ marks space-time latent cells whose projected camera footprint lies on a calibrated lamp or coil surface while unoccluded and free of intruding moving geometry. For the navigation lamp, lit and unlit frames composited from $I_0$ on the measured clock are encoded by H3's video VAE into reference latents $d$; for the stove coil, separately encoded hot and cold clips supply $d$ at each multi-frame latent time group. Given conditioning context latents $z_{\mathrm{context}}$ and active denoising mask $m_{\mathrm{denoise}}$, each denoising step updates the model input $z_{\mathrm{in}}$ elementwise via
\begin{align}
z_{\mathrm{in}}&\leftarrow\operatorname{where}(M,d,z_{\mathrm{context}}),\nonumber\\
m_{\mathrm{denoise}}&\leftarrow m_{\mathrm{denoise}}\land\neg M.
\label{eq:mask}
\end{align}
Clamping $z_{\mathrm{in}}$ and clearing $m_{\mathrm{denoise}}$ fixes measured surface states on $M$ while H3 denoises surrounding regions. In paired early-versus-late coil cooling tests, both rules use the exact intersection of unoccluded coil cells across the two motions and omit both latent time groups spanning a true physical shutoff; thus $M$ leaks no timing cue and H3 synthesizes the glow-to-dark transition itself. Deterministic \emph{post-render pixel overlays} paste the same calibrated reference pixels onto finished baseline frames as non-generative controls.

\setcounter{dbltopnumber}{2}
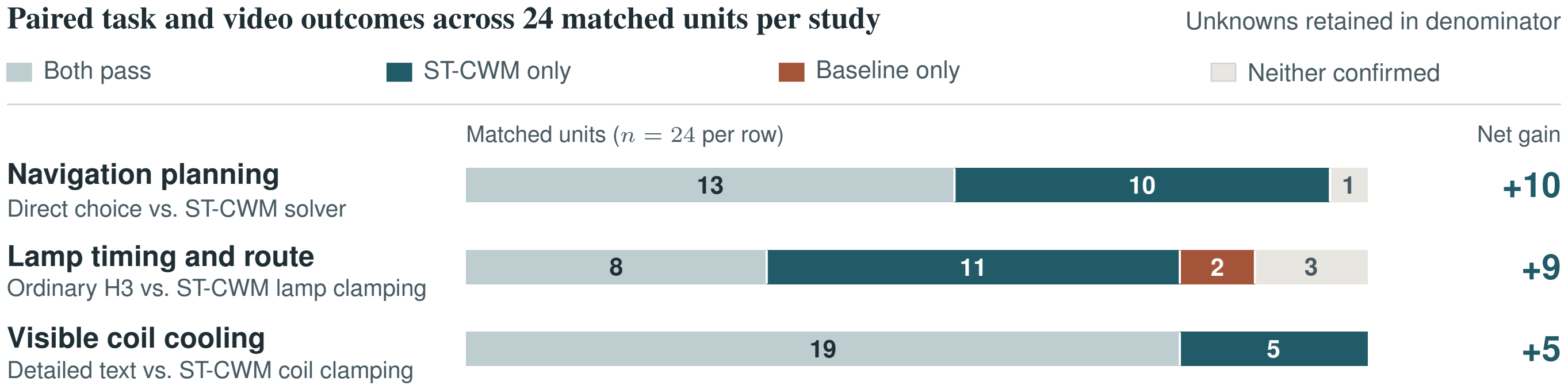
\begin{figure*}[!t]
\centering
\begingroup
\newcommand{\PairKey}[4]{%
   \path[fill=#2,draw=#3,line width=.45pt] (#1,20.5) rectangle ++(8,5.8);
   \node[west,text=ResultMuted] at ({#1+12},23.4){#4};}
\newcommand{\PairBlock}[5]{%
  \ifnum#3>0
    \path[fill=#4] ({152+(#2)*12.35},{#1-5.6}) rectangle ({152+(#2+#3)*12.35},{#1+5.6});
    \node[font=\sffamily\bfseries\PairFace{8.0}{9},text=#5] at
      ({152+(#2+.5*#3)*12.35},#1){#3};
  \fi}
\newcommand{\PairBand}[7]{%
   \node[west,font=\sffamily\bfseries\PairFace{9.4}{10.5}] at (1,{#1-2.8}){#2};
   \node[west,font=\sffamily\PairFace{7.7}{8.6},text=ResultMuted] at (1,{#1+7.6}){#3};
   \pgfmathtruncatemacro{\netGain}{#5-#6}
   \PairBlock{#1}{0}{#4}{ResultShared}{ResultInk}
   \PairBlock{#1}{#4}{#5}{ResultBlue}{white}
   \PairBlock{#1}{#4+#5}{#6}{ResultLoss}{white}
   \PairBlock{#1}{#4+#5+#6}{#7}{ResultNeither}{ResultMuted}
   \foreach \mark in {#4,{#4+#5},{#4+#5+#6}}{
      \pgfmathtruncatemacro{\splitN}{\mark}
      \ifnum\splitN<24
        \draw[white,line width=.72pt] ({152+\splitN*12.35},{#1-5.5})--++(0,11.0);
      \fi}
   \node[anchor=east,text=ResultBlue,font=\sffamily\bfseries\PairFace{11.4}{12.5}] at (512,#1){+\netGain};}
\resizebox{.995\linewidth}{!}{%
\begin{tikzpicture}[x=1pt,y=-1pt,every node/.style={inner sep=0pt,outer sep=0pt,text=ResultInk,font=\sffamily\PairFace{8.0}{9.4}},west/.style={anchor=west}]
  \path[use as bounding box] (0,0) rectangle (516,125);
  \node[west,font=\rmfamily\bfseries\PairFace{10.2}{11.8}] at (1,6.5){Paired task and video outcomes across 24 matched units per study};
  \node[anchor=east,text=ResultMuted] at (512,6.5){Unknowns retained in denominator};
  \PairKey{1}{ResultShared}{ResultShared}{Both pass}
  \PairKey{126}{ResultBlue}{ResultBlue}{ST-CWM only}
  \PairKey{255}{ResultLoss}{ResultLoss}{Baseline only}
  \PairKey{397}{ResultNeither}{ResultLine}{Neither confirmed}
  \draw[ResultLine,line width=.5pt] (1,34)--(512,34);
  \node[west,font=\sffamily\PairFace{7.4}{8.2},text=ResultMuted] at (152,44.5){Matched units ($n=24$ per row)};
  \node[anchor=east,font=\sffamily\PairFace{7.4}{8.2},text=ResultMuted] at (512,44.5){Net gain};
  \PairBand{60.5}{Navigation planning}{Direct choice vs.\ ST-CWM solver}{13}{10}{0}{1}
  \PairBand{87.5}{Lamp timing and route}{Ordinary H3 vs.\ ST-CWM lamp clamping}{8}{11}{2}{3}
  \PairBand{114.5}{Visible coil cooling}{Detailed text vs.\ ST-CWM coil clamping}{19}{5}{0}{0}
\end{tikzpicture}}
\endgroup
\caption{Paired changes in confirmed passes ($\mathsf{S}$). Each bar partitions 24 matched units by which arm satisfied the specification. On signal-arena videos (middle), both arms passed eight shared units; ST-CWM rescued eleven passes and lost two where robot tracking became unknown ($\mathsf{U}$).}
\label{fig:paired-test-changes}
\end{figure*}

\begin{table*}[!t]
\centering
\caption{Navigation action selection and surface-conditioned video fidelity across 24 matched units per study}
\label{tab:stcwm-paired-outcomes}
\begingroup
\ResultTableSetup
\noindent
\begin{minipage}[t]{.232\linewidth}
\raggedright
\stTabName{Navigation planning}\par\vspace{.20em}
\begin{tabular*}{\linewidth}[t]{@{}l@{\extracolsep{\fill}}rr@{}}
\toprule[.65pt]
\stTabHead{Window} & \stTabHead{Direct} & \stTabHead{ST-CWM} \\
\midrule[.3pt]
Early ($n=12$) & 12/12 & 12/12 \\
Late ($n=12$)  & 1/12 & \stMethod{11/12} \\
\cmidrule[.3pt]{1-3}
Tasks ($n=24$) & 13/24 & \stMethod{23/24} \\
Histories      & 76/120 & \stMethod{115/120} \\
\bottomrule[.5pt]
\end{tabular*}
\end{minipage}\hfill
\begin{minipage}[t]{.328\linewidth}
\raggedright
\stTabName{Lamp timing and route}\par\vspace{.20em}
\begin{tabular*}{\linewidth}[t]{@{}l@{\extracolsep{\fill}}rrrr@{}}
\toprule[.65pt]
\stTabHead{Film condition}&\stTabHead{$\mathsf{S}$}&\stTabHead{$\mathsf{V}$}&\stTabHead{$\mathsf{U}$}&\stTabHead{$\Delta$}\\
\midrule[.3pt]
Ordinary H3              &10&11&3&\hbox{---}\\
\stMethod{+ ST-CWM (lamp)}&\stMethod{19}&0&5&$+9$\\
\cmidrule[.3pt]{1-5}
Correct overlay          &21&0&3&$+11$\\
Opposite overlay         &0&22&2&$-10$\\
\bottomrule[.5pt]
\end{tabular*}
\end{minipage}\hfill
\begin{minipage}[t]{.400\linewidth}
\raggedright
\stTabName{Visible coil cooling}\par\vspace{.20em}
\begin{tabular*}{\linewidth}[t]{@{}l@{\extracolsep{\fill}}rrrrr@{}}
\toprule[.65pt]
\stTabHead{Film condition}&\stTabHead{$\mathsf{S}$}&\stTabHead{$\mathsf{V}$}&\stTabHead{$\mathsf{U}$}&\stTabHead{$\Delta$}&\stTabHead{MAE}\\
\midrule[.3pt]
Detailed event text       &19&5&0&\hbox{---}&11.17\\
\stMethod{+ ST-CWM (coil)}&\stMethod{24}&0&0&$+5$&\stMethod{1.33}\\
\cmidrule[.3pt]{1-6}
Heat-state text           &23&1&0&\hbox{---}&3.83\\
+ Correct overlay         &24&0&0&$+1$&0.67\\
\bottomrule[.5pt]
\end{tabular*}
\end{minipage}
\par\vspace{.55em}
\begin{minipage}{\linewidth}
\stNote{Teal highlights ST-CWM; \textbf{+ ST-CWM} rows clamp visible surface latents inside the base configuration directly above, whereas overlay rows paste calibrated reference pixels onto finished base videos. Navigation requires one policy per task to satisfy all five 240\,Hz histories. $\mathsf{S}$, $\mathsf{V}$ and $\mathsf{U}$ count satisfied, violated and unknown verdicts across 24 units per arm; $\Delta$ gives the signed change in $\mathsf{S}$ relative to the base row (\hbox{---}; Ordinary H3 for lamp overlays), and MAE is mean absolute error in frames relative to the $+24$-frame cooling shift across 12 paired seeds.}
\end{minipage}
\endgroup
\end{table*}

Finally, ST-CWM audits $\varphi$ across simulator traces $x_{0:T}$, proxies $p_{0:T}$, and generated RGB $v_{0:T}$ under three-valued Kleene runtime verification \citep{runtimeverification}, returning \emph{satisfied} ($\mathsf{S}$), \emph{violated} ($\mathsf{V}$), or \emph{unknown} ($\mathsf{U}$). Under Kleene conjunction, any falsified clause forces $\mathsf{V}$, whereas confirmed clauses conjoined with occluded or untrackable clauses evaluate to $\mathsf{U}$ ($\mathsf{V}\land\mathsf{U}=\mathsf{V}$, $\mathsf{S}\land\mathsf{U}=\mathsf{U}$); all $\mathsf{U}$ verdicts and planning abstentions stay in fixed denominators. Crucially, video monitors verify robot responses against \emph{every cue depicted in $v_{0:T}$}: an unrequested extra flash without a revisit evaluates to $\mathsf{V}$.

\section{Upstream Grounding, Transfer, and Text Limits}
\label{sec:exp-upstream}
Section~\ref{sec:exp-upstream} tests Hypothesis~1 (\emph{H1}: formal parsing plus solver search outperforms direct LLM action selection under coupled timing windows; Fig.~\ref{fig:paired-test-changes}, Table~\ref{tab:stcwm-paired-outcomes}), open-loop manipulation transfer across \PotPosesN{} poses, and activity-text limits across \PotFilmsN{} videos (Table~\ref{tab:kitchen-cohort}); Section~\ref{sec:exp-homes} audits unclamped multi-room navigation and unseen-room appearance drift (Table~\ref{tab:nav-decomposition}A); and Sections~\ref{sec:exp-lamp}--\ref{sec:exp-coil} test Hypothesis~2 (\emph{H2}: latent surface clamping outperforms text-only conditioning on zero-displacement state changes) alongside counterfactual clock swaps.

\subsection{Timing-Coupled Action Selection from Language (H1)}
\emph{Design.} Across two calibrated arena layouts, we cross two station-name bindings ($A,B$) with six second-arrival windows $[L,U]$ in Eq.~\eqref{eq:clock}: three early ($[58,70]$, $[63,73]$, $[66,76]$ frames post-cue) and three late ($[75,84]$, $[78,89]$, $[79,94]$), keeping first arrival in $[12,32]$ and hall return in episode frames 118--123. Each of \NavTasksN{} tasks requires one reactive policy to satisfy five held-out signal histories—blue or amber onset at 24\,Hz frame 6 or 12, plus no cue—replayed at 240\,Hz over 123 velocity commands (\NavHistN{} rollouts total). Both arms query bilingual Qwen3-8B \citep{qwen} once per task (greedy decoding with thinking enabled, 8,192-token cap) on identical Chinese instructions, scene measurements, and eight 24\,Hz neutral rehearsals; direct selection adds an action menu and relative-clock conversions, whereas ST-CWM parses bindings and bounds for the solver (evaluating parsing and search together).

\setcounter{dbltopnumber}{1}
\begin{figure*}[!t]
\centering\includegraphics[width=.88\textwidth]{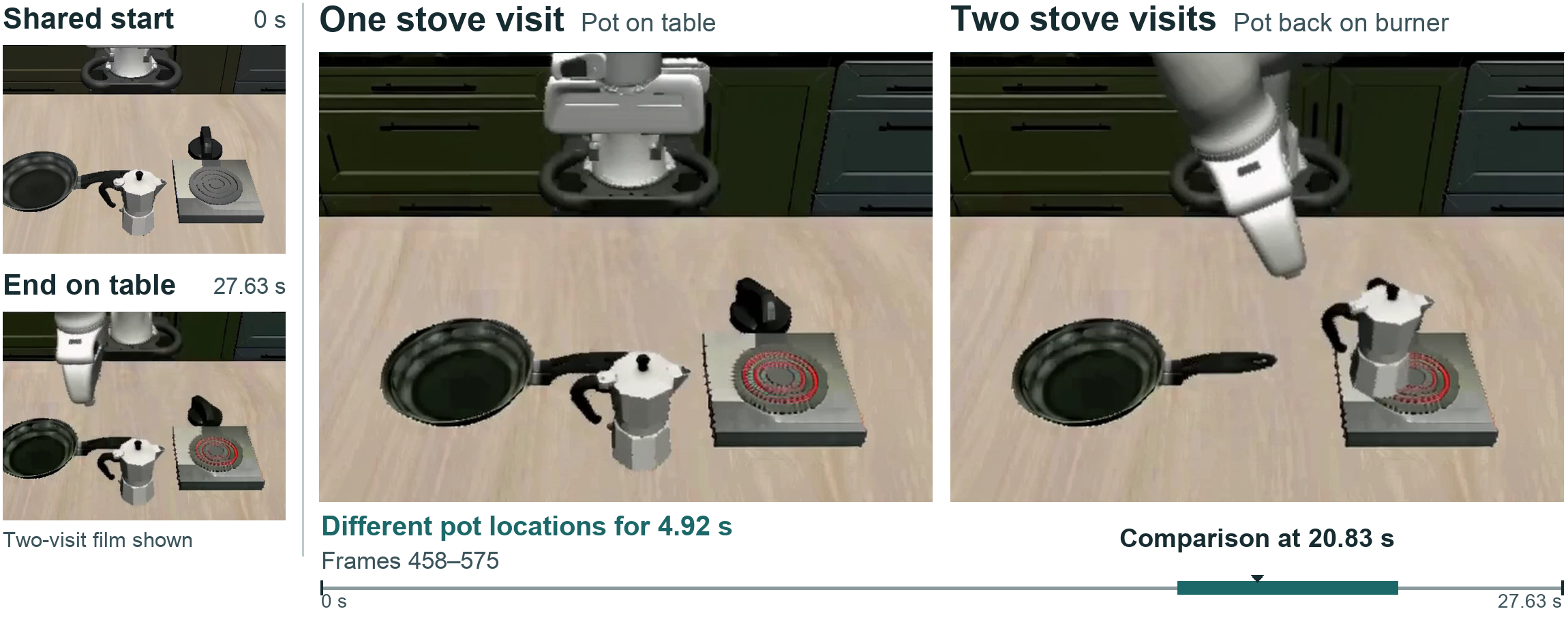}
\caption{Editing intermediate visit counts under identical start and terminal conditions in 664-frame (27.63\,s) H3 kitchen videos. Both start from the same RGB frame (top left) and end with the moka pot on the table beside a lit burner (bottom left). Across frames 458--575 (4.92\,s, teal bar; frame 500 at 20.83\,s shown), the single-visit rule leaves the pot on the table while the double-visit rule places it back on the glowing stove.}
\label{fig:potvisits}
\end{figure*}

\emph{Results and mechanism.} Direct selection satisfied all five histories on \NavDirectPass/\NavTasksN{} tasks (\NavDirectHist/\NavHistN{} histories) versus \NavSpecPass/\NavTasksN{} (\NavSpecHist/\NavHistN{} histories) for ST-CWM, a paired net gain of $+10$ tasks with zero losses (Fig.~\ref{fig:paired-test-changes}, top). Both solved all \NavDirectEarly/\NavEarlyN{} early tasks, whereas on late windows direct choice solved \NavDirectLate/\NavLateN{} versus \NavSpecLate/\NavLateN{} for ST-CWM—holding across window variants (5/8, 4/8, 4/8 versus 8/8, 7/8, 8/8), layouts (6/12, 7/12 versus 11/12, 12/12), and shared-policy triples (4/8 versus 7/8). In all 11 direct failures, Qwen3-8B chose the right station order and satisfied the no-cue history, but waited only 15 frames at the first station and entered the second at $67.2$ frames post-cue; waiting 28 frames shifted entry to $80.2$ frames inside every late window. ST-CWM's lone Layout~1 late failure included the hall inside a two-station route field and failed grammar validation.

\emph{Scope and phrasing sensitivity.} On simpler four-task checks without cross-station coupling, direct language tied formal input (4/4) under literal phrasing, but fell to 1/4 under inverted clause order and 0/4 under relative-time rewordings (11/12 versus 12/12 across three rewordings in an analogous kitchen check). Conversely, omitting frame-zero return anchoring in an earlier eight-task pilot caused all eight parses to misbind return to the signal clock (0/8), before one-sentence disambiguation restored 8/8; explicit clock origins are thus essential.

\begin{table}[!t]
\centering
\caption{Multi-stage kitchen manipulation across 24 initial pot poses: physical replay and 88-film H3 rendering}
\label{tab:kitchen-cohort}
\begingroup
\ResultTableSetup
\noindent\stTabName{A. Physical execution (24 poses per rule)}\par\vspace{.20em}
\begin{tabular*}{\columnwidth}{@{}l@{\extracolsep{\fill}}rrrr@{}}
\toprule[.65pt]
\stTabHead{World and task rule}&\stTabHead{$\mathsf{S}$}&\stTabHead{$\mathsf{V}$}&\stTabHead{Abst.}&\stTabHead{Both pass}\\
\midrule[.3pt]
Fitted scene, one visit    &21&0&3&\hbox{---}\\
Fitted scene, two visits   &23&0&1&20/24\\
\cmidrule[.3pt]{1-5}
Held-out replay, one visit &19&2&3&\hbox{---}\\
Held-out replay, two visits&5&18&1&5/24\\
\bottomrule[.5pt]
\end{tabular*}
\par\vspace{.55em}
\noindent\stTabName{B. 664-frame H3 rendering (44 fitted branches, 88 videos)}\par\vspace{.20em}
\begin{tabular*}{\columnwidth}{@{}l@{\extracolsep{\fill}}rrrr@{}}
\toprule[.65pt]
\stTabHead{Readout clause}&\stTabHead{$n$}&\stTabHead{Heat text}&\stTabHead{Activity}&\stTabHead{$\Delta$}\\
\midrule[.3pt]
Terminal 6-frame glow        &44&27/17/0&27/17/0&$0$\\
\quad 1, 2 visits ($\mathsf{S}$)&21, 23&15/21, 12/23&14/21, 13/23&${-}1,\,{+}1$\\
Glow + table-side pot        &40&26/14/0&26/14/0&$0$\\
Strict full-history rule     &44&0/0/44&0/0/44&$0$\\
\bottomrule[.5pt]
\end{tabular*}
\par\vspace{.45em}
\begin{minipage}{\columnwidth}
\stNote{Panel A counts satisfied ($\mathsf{S}$), execution violations ($\mathsf{V}$) and planning abstentions across 24 initial poses. Panel B reports $\mathsf{S}/\mathsf{V}/\mathsf{U}$ across all 44 fitted plans (25 shared glow passes, 2 heat-text-only, 2 activity-only, 15 shared failures); 40 branches have paired-rule pot calibration. Whereas the visual glow check falsifies clips below 32 warm pixels ($17\,\mathsf{V}$), the strict physical rule treats missing warm pixels as $\mathsf{U}$ for true burner heat, leaving all 44 pairs $\mathsf{U}$.}
\end{minipage}
\endgroup
\end{table}

\subsection{Multi-Stage Manipulation and Activity-Text Limits}
\emph{Fitted versus held-out physical execution.} Across \PotPosesN{} initial pot poses in the LIBERO kitchen, we paired each $I_0$ with two rules sharing the terminal goal of a table-side pot and lit burner in frames 658--663 (Fig.~\ref{fig:potvisits}). Using Eq.~\eqref{eq:hold}, the \emph{single-visit} rule requires a 25-frame cold-burner hold before ignition in 185--197 followed by table return; the \emph{double-visit} rule adds an intermediate return in 240--410, release, re-grasp, a second stove hold in 405--570, and final return. Retracting the open gripper after placement leaves the released pot unoccluded for $1.4\,\mathrm{s}$ rather than $0.5\,\mathrm{s}$. Fitted planning solved \PotFitSingle/\PotPosesN{} single-visit and \PotFitDouble/\PotPosesN{} double-visit poses with zero execution violations and four abstentions (Table~\ref{tab:kitchen-cohort}A; 20/24 poses solved both rules, and every trajectory violated the swapped rule).

On held-out replay from $x_0^{\star}$, single-visit controls transferred to \PotIndSingle/\PotPosesN{} poses (two poses kept burner heat and finger release but landed $1.06$ and $2.22\,\mathrm{mm}$ outside the table zone). Held-out double-visit replay, however, dropped to \PotIndDouble/\PotPosesN{} (18 violations) as discrepancies between fitted $\hat{x}_0$ and native $x_0^{\star}$ compounded across open-loop release and re-grasping, producing overlapping clause failures: 15 missed the second lift, 15 missed terminal table return, and seven shortened the 16-frame stove-support check (three failed double-visit replays satisfied the single-visit formula). Online visual-proprioceptive feedback repaired two known double-visit failures (0/2$\,\rightarrow\,$2/2) while matching open-loop replay on two prospective poses (1/2).

\setcounter{dbltopnumber}{2}
\begin{figure*}[!t]
\centering\includegraphics[width=.86\textwidth]{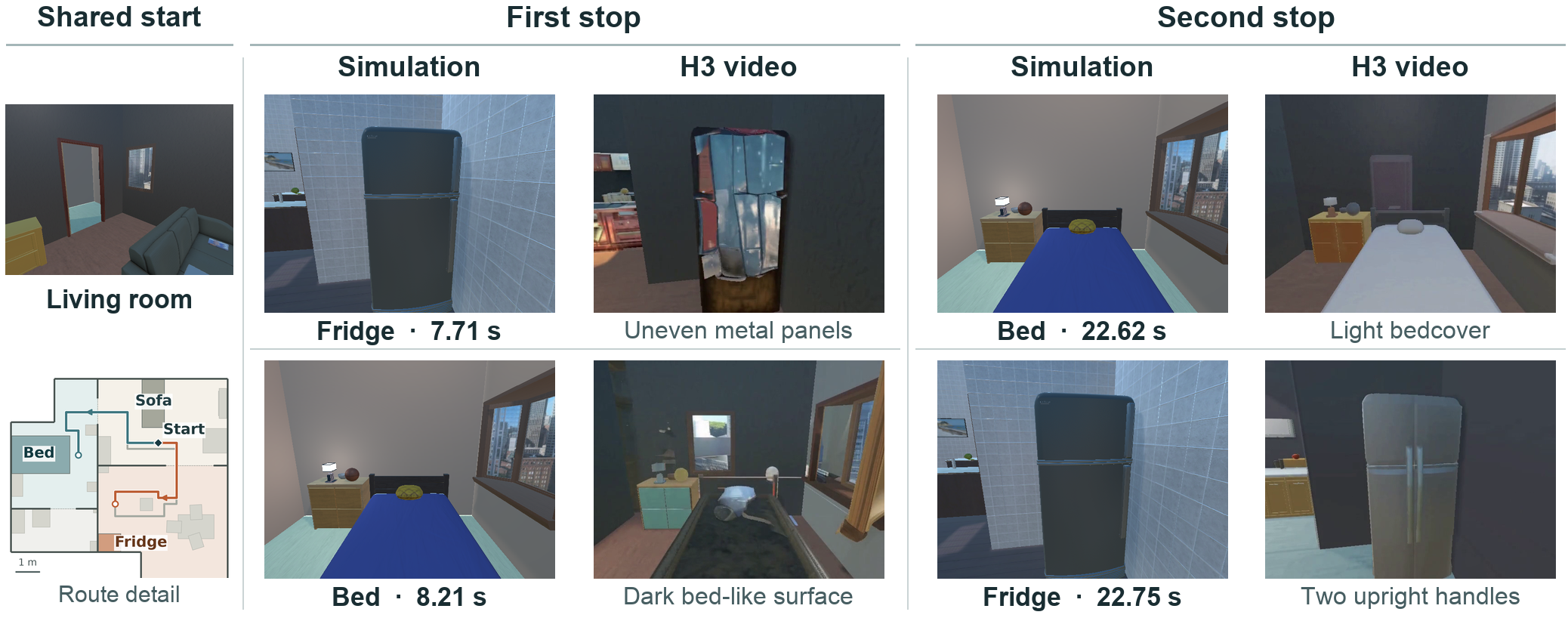}
\caption{Reversing two stops from the same living-room view in ProcTHOR house 43. The upper route visits the fridge before the bed; the lower visits the bed first. Each simulation frame pairs with the H3 video frame at the same instant. At identical kitchen camera poses, the fridge renders as uneven metal panels above and with two upright handles below.}
\label{fig:home}
\end{figure*}

\begin{figure*}[!t]
\centering\includegraphics[width=.86\textwidth]{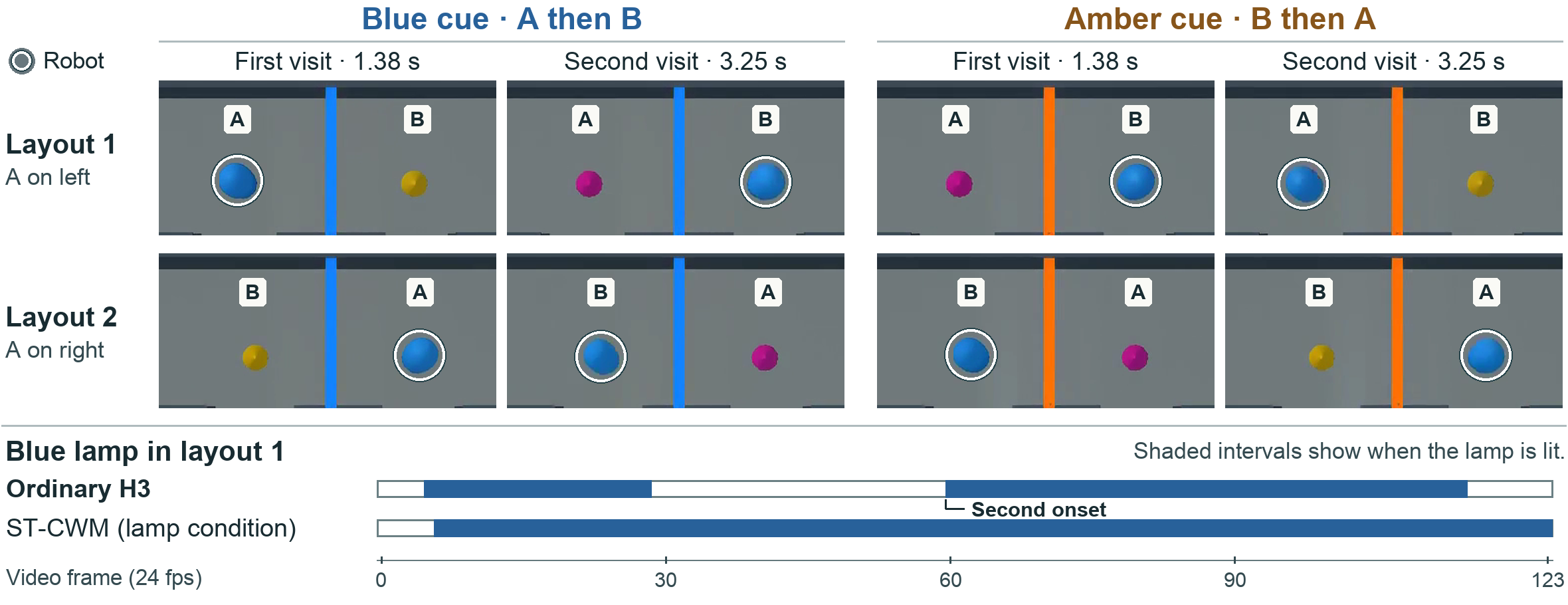}
\caption{Signal-arena responses across two layouts and two trigger colors (top, ST-CWM lamp-conditioned H3 videos at 1.38\,s and 3.25\,s) alongside measured lamp timelines in Layout 1 (bottom). Blue cues prescribe $A\rightarrow B$ and amber cues prescribe $B\rightarrow A$; swapping layouts swaps the side of station $A$. In ordinary H3, an unrequested second onset at frame 60 creates a new patrol obligation that the single-pass trajectory never fulfills.}
\label{fig:signalroutes}
\end{figure*}
\setcounter{dbltopnumber}{1}

\emph{Zero net gain from activity text across 88 long videos.} To isolate rendering from upstream transfer drift, we rendered all \PotRenderableN{} fitted-scene trajectories into paired 664-frame H3 videos comparing baseline heat-state text against chunk-aligned activity text (\PotFilmsN{} videos, seed 42; Table~\ref{tab:kitchen-cohort}B). While pixel templates separate table- and stove-side pot positions across frames 458--575 ($4.92\,\mathrm{s}$, Fig.~\ref{fig:potvisits}) and blinded VLM readers counted visits across both four-clip pilot poses (8/8 videos), automated pixel scoring across all \PotRenderableN{} pairs showed no net benefit from activity text on persistent surface state. Both prompts reached \PotOrdGlow/\PotRenderableN{} on terminal six-frame glow ($27\,\mathsf{S}$, $17\,\mathsf{V}$, $0\,\mathsf{U}$, with 25 shared passes and two swaps each way; $\Delta=0$, and 16/24 versus 15/24 on the 24 trajectories that also passed held-out replay) and \PotOrdTerm/\PotCalibratedN{} on the \PotCalibratedN{} dual-template calibrated branches. Whereas the visual glow check falsifies clips below 32 warm pixels ($17\,\mathsf{V}$), the strict physical rule treats missing warm pixels as inconclusive ($\mathsf{U}$) for true burner state and cannot certify monocular finger clearance, leaving all 44 pairs $\mathsf{U}$ ($0\,\mathsf{S},0\,\mathsf{V},44\,\mathsf{U}$). In a single-video diagnostic with 216 unoccluded lit frames where both text modes held glow in 109/216 frames (0/6 terminal), final-chunk coil clamping via Eq.~\eqref{eq:mask} restored 178/216 (6/6 terminal), motivating H2.

\section{Rendering Fidelity and Clock Interventions}
\subsection{Landmark Visit Order in Furnished Homes}
\label{sec:exp-homes}
Starting from one living-room image in three ProcTHOR validation homes (development house 43 plus metadata-screened houses 349 and 399), reversing ``stop two seconds facing the fridge, then the bed, then return'' switched which room the robot entered first (Fig.~\ref{fig:home}). All six native routes satisfied their own rule, violated the reversed rule at the first room gate, and preserved 12/12 stationary stops plus all six returns under cross-route proxy matching.%
\begin{table}[!t]
\centering
\caption{Blinded landmark recognition in furnished homes (24 videos) and signal-arena clause decomposition (96 videos)}
\label{tab:nav-decomposition}
\begingroup
\ResultTableSetup
\noindent\stTabName{A. Furnished homes (3 homes $\times$ 2 orders $\times$ 4 seeds)}\par\vspace{.20em}
\begin{tabular*}{\columnwidth}{@{}l@{\extracolsep{\fill}}rrr@{}}
\toprule[.65pt]
\stTabHead{Stratum}&\stTabHead{Ordered pair}&\stTabHead{Clear stops}&\stTabHead{Return}\\
\midrule[.3pt]
House 43 (development)   &5/8&13/16&8/8\\
House 349 (screened)     &3/8&11/16&8/8\\
House 399 (screened)     &3/8&11/16&8/8\\
\cmidrule[.3pt]{1-4}
All 24 films             &11/24\;(0\,$\mathsf{V}$, 13\,$\mathsf{U}$)&35/48&24/24\\
\bottomrule[.5pt]
\end{tabular*}
\par\vspace{.55em}
\noindent\stTabName{B. Signal arena clauses (24 units, $\mathsf{S}/\mathsf{V}/\mathsf{U}$)}\par\vspace{.20em}
\begin{tabular*}{\columnwidth}{@{}l@{\extracolsep{\fill}}rrrr@{}}
\toprule[.65pt]
\stTabHead{Film condition}&\stTabHead{Clock}&\stTabHead{Response}&\stTabHead{Joint}&\stTabHead{Strict}\\
\midrule[.3pt]
Ordinary H3               &12/11/1&16/4/4&10/11/3&0/4/20\\
\stMethod{+ ST-CWM (lamp)}&\stMethod{24/0/0}&\stMethod{19/0/5}&\stMethod{19/0/5}&\stMethod{0/0/24}\\
Correct overlay           &24/0/0&21/0/3&21/0/3&0/0/24\\
Opposite overlay          &24/0/0&0/22/2&0/22/2&0/22/2\\
\bottomrule[.5pt]
\end{tabular*}
\par\vspace{.45em}
\begin{minipage}{\columnwidth}
\stNote{Panel A reports blinded VLM recognition on anonymized videos (beds 24/24, fridges 11/24; seeds 42, 73, 91, 137 scored 3/6, 4/6, 2/6, 2/6). Panel B separates lamp schedule (frames 0--5 off, 6--123 on), patrol response to every depicted onset, their conjunction ($\text{Joint}=\text{Clock}\land\text{Response}$), and the physical task formula ($\text{Strict}=\text{Response}\land\text{wall clearance}$).}
\end{minipage}
\endgroup
\end{table}

Rendering the six routes across four full-episode seeds (42, 73, 91, 137; 4,654 native frames across the six routes per seed) produced \HomeN{} videos with \HomeStops{} scheduled stops (Table~\ref{tab:nav-decomposition}A). Optical flow confirmed camera stationarity across all 47 frame pairs in 46/\HomeStops{} stops (46/47 pairs in the other two). Blinded VLM readers (exact VLM checkpoint unarchived) inspected each anonymized full video and a 24-frame uniform overview without target names or simulator views, and free-response descriptions were coded against unblinded route keys: readers identified the bed in \HomeN/\HomeN{} videos, home return in \HomeN/\HomeN{}, and the fridge in \HomeBoth/\HomeN{}—confirming both stops in order in \HomeBoth/\HomeN{} videos (\HomeHit/\HomeStops{} stops) with zero order reversals ($0\,\mathsf{V}$, $13\,\mathsf{U}$). First-stop single-frame naming on seed 42 scored 6/6 on native RGB, 6/6 on proxies, and 4/6 on H3 (one fridge read as a wicker hamper), localizing $\mathsf{U}$ verdicts to unseen-room appearance synthesis rather than path error.

\subsection{Signal Timing and Depicted-Cue Obligations (H2)}
\label{sec:exp-lamp}
\begin{figure*}[!t]
\centering\includegraphics[width=.87\textwidth]{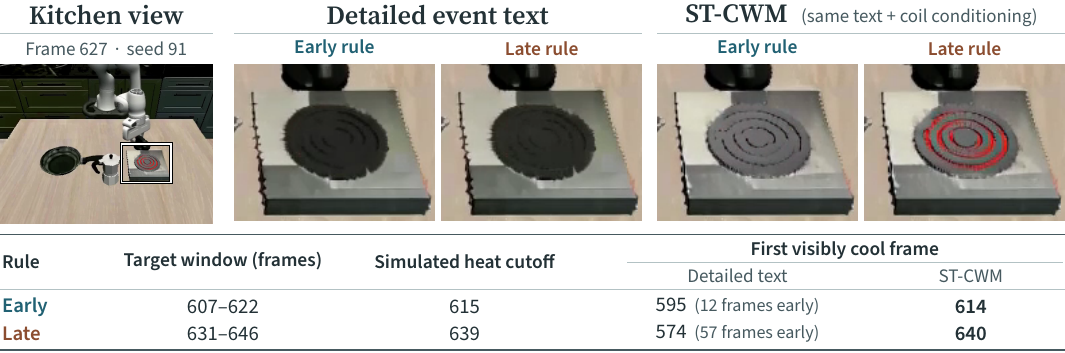}
\caption{At frame 627 (seed 91), the early-rule coil should be dark and the late-rule coil should still glow. Only ST-CWM depicts both states accurately. The context box marks the region enlarged in all four crops; the embedded table compares simulated thermal cutoffs against the first rendered frame staying below 32 warm pixels (parentheses give frames prior to target-window onset).}
\label{fig:stove}
\end{figure*}
Crossing two arena layouts, two trigger colors (blue, amber), and six seeds (pooling pilot seed 42 with five replication seeds 101--105) gave \LampN{} matched units across four arms (48 generated 124-frame videos plus 48 deterministic post-render overlays on ordinary H3; Fig.~\ref{fig:signalroutes} and Table~\ref{tab:nav-decomposition}B), all sharing 240\,Hz-verified motion and noise. A video satisfies the visible joint check ($\text{Clock}\land\text{Response}$) only if the lamp stays dark for frames 0--5, displays the prescribed color continuously through frames 6--123, and the tracked robot completes the required patrol for \emph{every} depicted onset.

Ordinary H3 satisfied only \LampPlain/\LampN{} units ($10\,\mathsf{S}$, $11\,\mathsf{V}$, $3\,\mathsf{U}$), violating the display clock on 11 videos and cue response on four—including two videos that hallucinated three extra confirmed rising edges (such as frame 60 in Fig.~\ref{fig:signalroutes}, bottom), none of which the robot answered. ST-CWM lamp clamping achieved $24\,\mathsf{S}$ on display clock and \LampSurface/\LampN{} joint passes ($19\,\mathsf{S}$, $0\,\mathsf{V}$, $5\,\mathsf{U}$: $+11$ rescued passes against $2$ tracking-induced unknowns, net $+9$; Fig.~\ref{fig:paired-test-changes}). Correct overlay reached \LampPost/\LampN{} ($21\,\mathsf{S}$, $0\,\mathsf{V}$, $3\,\mathsf{U}$), whereas opposite overlay scored $24\,\mathsf{S}$ on its written clock but $0\,\mathsf{S}$, $22\,\mathsf{V}$, $2\,\mathsf{U}$ on response (two seed-105 clips had untrackable hulls), confirming that readout enforces cue-motion agreement. Evaluating the strict physical rule ($\text{Response}\land\text{continuous wall clearance}$, without the external display-clock conjunct) propagated the four ordinary response violations ($0\,\mathsf{S}$, $4\,\mathsf{V}$, $20\,\mathsf{U}$) and gave $0\,\mathsf{S}$, $0\,\mathsf{V}$, $24\,\mathsf{U}$ under conditioning.

\subsection{Visible Coil Cooling and Clock Isolation (H2)}
\label{sec:exp-coil}
\begin{figure}[!t]
\centering\includegraphics[width=.80\columnwidth]{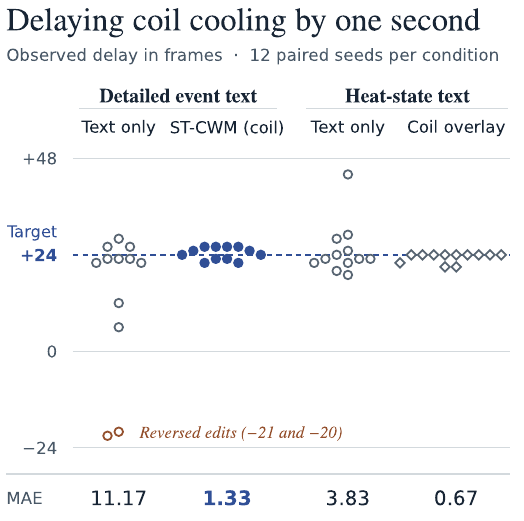}
\caption{Observed visible delay when shifting the requested cooling window 24 frames later across 12 paired seeds (\emph{Heat-state text} matches Table~\ref{tab:stcwm-paired-outcomes}). Negative values indicate reversed early/late ordering.}
\label{fig:shift}
\end{figure}
\emph{Matched one-second window shift.} On one kitchen pose, shifting permitted thermal cutoff by 24 frames ($[607,622]\rightarrow[631,646]$) schedules the reverse knob turn at frame 573 or 597; heat ceases at frame 615 or 639 in fitted simulation and 614 or 638 on held-out replay. Because burner heat cuts off below $0.5\,\mathrm{rad}$ while mechanical shutoff requires a negative knob angle (met across all six terminal frames only in the early fitted run), visual scoring tracks disappearance of coil glow: staying lit from frame 568 until one drop below 32 warm pixels in-window and remaining dark through frame 663 (all 96 verdicts were invariant at thresholds of 16 and 64 pixels).

Pooling two pilot final-segment seeds (73, 91) with ten replication seeds (101--110) from a shared 0--573 generated prefix gave \HeatN{} four-arm units (72 generated continuations plus 24 deterministic overlays on heat-state text; Table~\ref{tab:stcwm-paired-outcomes}, right). Detailed event text—appending measured knob-contact timestamps to heat-state text—satisfied \HeatDetailed/\HeatN{} units (8/12 seed pairs), whereas adding ST-CWM coil clamping to the identical text, proxy, and noise recovered all \HeatSurface/\HeatN{} units (12/12 pairs, $+5$ gain; blinded VLM readers on the pilot clips noted a slight stove-plate brightness step at chunk boundary frame 574). Simpler heat-state text reached \HeatPlain/\HeatN{} (11/12 pairs), showing that verbose contact timestamps can perturb diffusion timing, and its pixel overlay achieved \HeatPost/\HeatN{}.

Pairing early and late videos by seed tests whether the one-second edit produces a $+24$-frame visual delay (Figs.~\ref{fig:stove} and~\ref{fig:shift}). With detailed event text alone, the late-rule video cooled \emph{earlier} than the early-rule video at two seeds ($595\rightarrow 574$, $\Delta=-21$ at seed 91; $614\rightarrow 594$, $\Delta=-20$ at seed 101) and missed the late window at seed 108 ($615\rightarrow 621$, $\Delta=+6$), giving MAE $11.17$ frames ($3.83$ for heat-state text). ST-CWM coil clamping kept every shift in $+22$ to $+26$ frames (MAE $1.33$; overlay $0.67$), although both transition groups were omitted from $M$ and synthesized by H3.

\emph{Counterfactual clock isolation.} Moving the window alters both knob motion and the supplied rendering clock. Holding motion, proxy, detailed text, mask $M$, and seed-73 noise fixed while exchanging hot/cold assignments on 30 of 124 conditioned cells shifted visible cooling from frame 615 to 639 (early action) and from 639 to 618 (late action; Fig.~\ref{fig:overview}, right). Each counterfactual clip satisfied the swapped window while violating its executed window, proving that latent event clocks govern rendered timing at fixed motion.

\section{Discussion and Conclusion}
ST-CWM shows that one bounded spatiotemporal specification can select robot actions, condition frozen video generation, and audit failures across physical and visual layers. Formalizing relative clocks resolved cross-station dwell coupling (\NavSpecLate/\NavLateN{} versus \NavDirectLate/\NavLateN{} on late windows), while held-out replay across \PotPosesN{} poses separated valid plans (\PotFitDouble/\PotPosesN{}) from multi-grasp drift (\PotIndDouble/\PotPosesN{}). Across \PotFilmsN{} kitchen videos, activity-timed text gave zero net gain on persistent stove glow ($\Delta=0$), whereas latent surface clamping eliminated cue violations and locked one-second thermal shifts within two frames across 12 seeds.

Three limitations define next steps. First, crossing output representation (action ID versus specification) with solver access on unseen floorplans will separate formal representation from search in H1. Second, on fixed cameras and unobstructed planar surfaces, post-render overlays matched or slightly led within-diffusion clamping (\LampPost/\LampN{} lamp, \HeatPost/\HeatN{} coil), and clamping introduced a slight brightness step at frame 574; moving cameras, reflections, and dynamic partial occlusions (a pot rim crossing glowing coils) should favor generative clamping over 2D pasting. Third, monocular RGB leaves contact forces, millimeter bounds, and knob angles \emph{unknown}, and unseen rooms induce appearance drift (\HomeBoth/\HomeN{} fridges via VLM readers, awaiting human rating). Multi-view or tactile sensing, closed-loop re-grasping, and policy training on rule-verified videos will link spatiotemporal fidelity to robot competence.

\renewcommand{\bibfont}{\footnotesize\linespread{0.90}\selectfont\clubpenalty100\widowpenalty100\interlinepenalty0}
\setlength{\bibsep}{0pt plus 0.2pt}
\bibliographystyle{plainnat}
\bibliography{references}
\end{document}